\documentclass[manuscript,screen,nonacm]{acmart}

\usepackage{booktabs}
\usepackage{array}
\usepackage{enumitem}
\usepackage{soul}
\usepackage{tabularx}
\usepackage{ltablex}
\keepXColumns  
\usepackage{xurl}

\usepackage{tcolorbox}

\usepackage{array}
\newcolumntype{L}{>{\raggedright\arraybackslash}X}
\usepackage{pifont}

\title{When EU courts ask for explanations, is XAI fit for purpose?}

\author{Mara Seyfert}
\authornote{Joint first authors.}
\affiliation{%
  \institution{University of T\"{u}bingen and CZS Institute for Artificial Intelligence and Law}
  \city{T\"{u}bingen}
  \country{Germany}
}

\author{Vongai Mitchell Makuwaza}
\authornotemark[1]
\affiliation{%
  \institution{University of T\"{u}bingen, CZS Institute for Artificial Intelligence and Law, and African Institute for Mathematical Sciences}
  \city{T\"{u}bingen and M'bour}
  \country{Germany and Senegal}
}

\author{Gunnar K\"{o}nig}
\affiliation{%
  \institution{University of T\"{u}bingen and T\"{u}bingen AI Center}
  \city{T\"{u}bingen}
  \country{Germany}
}

\author{Timo Freiesleben}
\affiliation{%
  \institution{University of Magdeburg}
  \city{Magdeburg}
  \country{Germany}
}

\author{Emmanouil Bougiakiotis}
\affiliation{%
  \institution{University of T\"{u}bingen}
  \city{T\"{u}bingen}
  \country{Germany}
}

\author{Mich\`{e}le Finck}
\affiliation{%
  \institution{University of T\"{u}bingen and CZS Institute for Artificial Intelligence and Law}
  \city{T\"{u}bingen}
  \country{Germany}
}

\author{Ulrike von Luxburg}
\affiliation{%
  \institution{University of T\"{u}bingen, T\"{u}bingen AI Center, and CZS Institute for Artificial Intelligence and Law}
  \city{T\"{u}bingen}
  \country{Germany}
}

\author{Kristof Meding}
\affiliation{%
  \institution{University of T\"{u}bingen and CZS Institute for Artificial Intelligence and Law}
  \city{T\"{u}bingen}
  \country{Germany}
}

\authorsaddresses{
Authors' Contact Information: Mara Seyfert, \href{mailto:mara.seyfert@uni-tuebingen.de}{mara.seyfert@uni-tuebingen.de}, and Vongai Mitchell Makuwaza, \href{mailto:vmmakuwaza@aimsammi.org}{vmmakuwaza@aimsammi.org}.
}

\begin{document}



\begin{abstract}
If a hiring algorithm rejects your job application, does the company owe you an explanation? For almost a decade, scholars debated whether the General Data Protection Regulation (GDPR) grants such a right. In its landmark ruling \textit{Dun \& Bradstreet Austria} (C-203/22), the Court of Justice of the European Union confirmed that the GDPR provides a right to explanation of decisions based solely on automated decision-making. Still, it remains an open question whether explainable artificial intelligence (XAI) methods from machine learning can actually meet the Court's standards. 
To address this, we derive four requirements from the judgment: an explanation must (1) concern the individual decision, (2) reveal the logic actually applied to the person's data, (3) be intelligible to them, and (4) enable them to contest the outcome. Using worked examples of individual decisions, we argue that widely used and promising local post-hoc explanations can meet these requirements for simple models but not for complex ones. There, explanations become unfaithful to the model and are hard to interpret for non-experts, and some grounds for contesting a decision are not visible in any explanation. As a practical consequence, the Court's standard can be reliably met only by simple models. Where complex models are used nonetheless, XAI methods need to be complemented by additional information and more targeted procedures, including a clarification of what contestation entails.

\end{abstract}

\maketitle

\section{Introduction}
Does the General Data Protection Regulation (GDPR) grant a right to an explanation to people subject to a decision based solely on automated processing? For almost a decade, this question was the subject of extensive scholarly debate \citep{goodman2017european, wachter2017right, edwards2017slave, Selbst2017, kaminski2019right, malgieri2017right}. The Court of Justice of the European Union (CJEU) addressed this question in its February 2025 judgment in \textit{Dun \& Bradstreet Austria} (C-203/22). It confirmed that ``Article 15(1)(h) of the GDPR affords the data subject a genuine right to an explanation as to the functioning of the mechanism involved in automated decision-making of which that person was the subject and of the result of that decision'' \citep[para.~57]{DunBradstreet2025}, reading the provision in light of Recital~71 GDPR. The Court did so with regard to decisions within the meaning of Article~22(1) GDPR, that is, decisions ``based solely on automated processing''. Since it is only with regard to such decisions that the existence of a right to explanation is certain, we restrict the scope of this paper to them (hereafter simply \emph{automated decisions}).\footnote{The questions of when an algorithmic prediction qualifies as a decision and what level of human involvement is necessary for a decision to not count as ``based solely on automated processing'' (Art. 22(1) GDPR) are themselves subject to debate and beyond the scope of this paper. We refer the interested reader to related work and case law~\citep{wachter2017right, wp29_2018_adm, veale2018clarity, SCHUFA2023, binns2021your, Genicot2023}.}

The ruling matters beyond the case itself. The GDPR applies to the processing of personal data in many consequential settings including hiring, credit, access to healthcare, and social services. In these settings decisions may depend on predictions or scores generated by machine learning (ML) algorithms whose internal operation is not accessible to the affected individual. When the outcome is unfavourable, the natural question is: \emph{``Why did this happen?''}

Explainable AI (XAI) offers a wide range of tools meant to answer this question~\citep{lipton2018mythos}. This includes counterfactuals~\citep{wachter2017counterfactual}, SHAP~\citep{Lundberg2017}, and anchors~\citep{Ribeiro2018}. A rejected job applicant might receive a counterfactual explanation indicating what would need to change for a different outcome, or a SHAP explanation attributing contributions to the features of their application. XAI research frequently invokes the right to explanation as motivation~\citep{Guidotti2018, arrieta2020explainable, adadi2018peeking}, making these methods natural candidates for providing the explanations the law requires.
However, there are reasons to doubt whether outputs from XAI methods can actually meet the legal standard. Different methods can contradict each other on the same decision, even on whether a feature raised or lowered the predicted outcome~\citep{Krishna2022}. Feature attributions can also assign importance to features that played no role in a prediction~\citep{Huang2024}, steering contestation towards irrelevant factors, and short explanations of complex models may reveal little about how those models actually decide~\citep{Guenther2026}. Consequently, the explanation a data subject receives may depend on the data controller's choice of method rather than the decision itself~\citep{Bordt2022}. Moreover, XAI methods are typically evaluated on properties such as faithfulness (how accurately an explanation reflects the model's behaviour) and comprehensibility (how easily humans can understand it) \citep{Guidotti2018,Nauta2023}. 
Important as these properties are, the question remains whether explanations that satisfy them are legally sufficient. Comparatively little work has examined this question~\citep{Fresz2026}.

The CJEU's judgment in \emph{Dun \& Bradstreet Austria} provides an important basis for doing so. The Court held that Article~15(1)(h) GDPR entitles data subjects to an explanation of the procedure and principles actually applied to their personal data in order to obtain their specific result. The explanation should be provided in a concise and intelligible form that enables the data subjects to understand and contest the decision. 
This raises a question that is both legal and technical: what information must an explanation convey, and to what extent can existing XAI methods provide it?
We address this question in two steps. As the Court does not set out a checklist, we first distil four legal requirements from its reasoning. Second, we then use the legal requirements to assess whether widely used local post-hoc explanations meet them. Using worked examples of individual decisions, we argue that these explanations can meet the requirements for simple models but not for complex ones. For complex models, explanations become unfaithful to the model and are hard for non-experts to interpret, and some grounds for contesting a decision are not visible in any explanation. As a practical consequence, the Court's standard can be reliably met only by simple models. For complex models, XAI methods must be complemented by additional information and targeted procedures, including clarity on what contestation entails.

\paragraph{Our main contributions are as follows:}
\begin{itemize}[leftmargin=*]
\item \textbf{We distil four requirements for explanations of decisions based solely on automated processing from the CJEU's judgment in \emph{Dun \& Bradstreet Austria}:}  Explanations should (1) be decision-specific, (2) reveal what personal data was used and the logic applied to make the decision, (3) be intelligible to individuals subject to decisions, and (4) enable individuals to  contest decisions (Section~\ref{legalreqs}).

\item \textbf{We examine the extent to which existing XAI methods can meet these legal requirements:}  We identify limitations that may prevent XAI explanations from meeting the Court's standard in practice (Section~\ref{sec:xai}).

\item \textbf{We show what these findings imply for the choice of ML models and the design of
explanations:} We argue that explanations should be understood more broadly than the output of individual XAI methods and discuss the need for procedures that complement technical explanations with additional means of supporting individual understanding and contestation (Section~\ref{discussion}).
\end{itemize}

\section{Background}
This section provides the legal and technical background needed to follow our analysis. Section~\ref{gdpr} introduces the GDPR's provisions on automated decision-making and the instruments through which they are interpreted. Section~\ref{explanationrights} traces the scholarly debate over whether these provisions give rise to a ``right to explanation'', and how the CJEU resolved it. Section~\ref{xaiandContestability} reviews XAI with a focus on contestability. Readers familiar with data protection law in the European Union (EU) may proceed directly to Section~\ref{xaiandContestability}.

\subsection{The General Data Protection Regulation}
\label{gdpr}
The General Data Protection Regulation (Regulation (EU) 2016/679, GDPR) is the EU's landmark law governing how personal data may be collected and processed. It gives effect to the fundamental right to the protection of personal data enshrined in Article~8 of the Charter of Fundamental Rights of the EU. The legal basis of the GDPR is Article~16 of the Treaty on the Functioning of the European Union (TFEU).
As a regulation, the GDPR is directly applicable in all EU Member States and takes precedence over conflicting national law. Developers and deployers therefore largely face one set of rules across the EU, which creates a level playing field. This harmonisation is not complete, however: opening clauses leave Member States room to legislate on specific matters, including the authorisation of automated decision-making (Art.~22(2)(b) GDPR). The GDPR is broad in reach: it applies across sectors to public and private actors alike, as well as to organisations outside the EU that offer goods or services to, or monitor the behaviour of, people in the EU (Art.~3(2) GDPR). 

For ML practitioners, the GDPR matters because it applies whenever personal data is processed (Arts.~2(1) and 4(2) GDPR), be it to train a model or to make predictions about individuals. Personal data is defined broadly, as any information relating to an identified or identifiable person (Art.~4(1) GDPR), and thus covers much of the data that ML applications rely on. 
Two roles within the GDPR are central to this paper: the \textit{data subject} is the person to whom personal data relate (Art.~4(1) GDPR), and the \textit{controller} is the entity that determines the purposes and means of the processing (Art.~4(7) GDPR). In the settings we study, the data subject is the individual being scored or classified, and the controller is the entity that deploys the model and thus owes the obligations discussed below. 

The text of the GDPR rarely settles what it requires in a given case; its substance emerges from the interplay of binding law and accompanying guidance, which \citet{kaminski2019right} describes as collaborative governance. Besides the articles, which constitute the binding core legal text, the GDPR contains numerous recitals. The recitals are not legally binding but shed light on the legislator's intent with respect to each article and therefore provide important interpretation guidance. Further guidance comes from the European Data Protection Board (EDPB), which brings together the national data protection authorities. Its guidelines are not binding either but indicate how regulators will enforce the law. Among those are the Guidelines on Automated individual decision-making and Profiling ~\citep{wp29_2018_adm}, which were adopted from the EDPB's predecessor, the Article~29 Working Party (WP29).

Within the complex European legal landscape, one court has the final word on the interpretation of EU law, including the GDPR: the Court of Justice of the European Union (CJEU). 
It exercises this role mainly through preliminary rulings, in which national courts refer questions of interpretation to it (Article~267 TFEU). Its answers bind the referring court and, in practice, also other national courts facing similar issues. The CJEU does not, however, decide the dispute itself: it takes the facts as presented by the referring court, which then applies the answer to them. Because these answers are usually framed in general terms rather than tailored to the individual case, CJEU rulings can become landmark decisions that settle long-running legal debates.

The GDPR addresses automated decision-making explicitly in Articles~13 -- 15 and 22, all part of Chapter~III on the rights of the data subject. Articles~13 -- 15 GDPR give data subjects a right to be informed about the processing of their personal data, proactively by the controller (Arts.~13--14 GDPR) and upon the data subject's request (Art.~15 GDPR). Where automated decision-making is involved, they entitle the data subject to information about:

\begin{quotation}
    [T]he existence of automated decision-making, including profiling, referred to in Article 22(1) and (4) and, at least in those cases, meaningful information about the logic involved, as well as the significance and the envisaged consequences of such processing for the data subject~(Arts. 13(2)(f), 14(2)(g), 15(1)(h) GDPR). 
\end{quotation}

Although all articles share the same wording, Articles~13 and 14 apply at or shortly after the time of data collection, possibly before any decision has been taken. Only Article~15, which can be invoked at any time, reliably grants access to information after an automated decision has been taken~\citep{wachter2017right}.

The GDPR further establishes safeguards. Article~22 GDPR grants data subjects the right ``not to be subject to a decision based solely on automated processing, including profiling, which produces legal effects concerning him or her or similarly significantly affects him or her'' (Art.~22(1) GDPR). Although phrased as a right, this is understood as a prohibition in principle \citep{wp29_2018_adm} and has three exceptions. First, the necessity of automated decision-making for a contract between the data subject and the controller; second, authorisation by Union or Member State law; and third, if the data subject gave explicit consent. In cases where the first or third exception applies,

\begin{quotation}
    the data controller shall implement suitable measures to safeguard the data subject's rights and freedoms and legitimate interests, at least the right to obtain human intervention on the part of the controller, to express his or her point of view and to contest the decision~(Art. 22(3) GDPR).
\end{quotation}

\subsection{Explanation rights in the EU}
\label{explanationrights}

It is the combination of the data subject's right to contest a decision made by automated means under Article~22 GDPR and the right to ``meaningful information about the logic involved'' under Article~15 GDPR that has sparked extensive controversy around the so-called ``right to explanation'' in the GDPR~\citep{goodman2017european, wachter2017right, edwards2017slave, Selbst2017, kaminski2019right, malgieri2017right}. 
Only weeks after the GDPR was adopted in 2016,
~\citet{goodman2017european} read the right to ``meaningful information about the logic involved'' in Articles~13 -- 15 GDPR as a ``right to explanation''. \citet{wachter2017right} challenged this reading. They argued that Articles~13 -- 14 GDPR only require ex ante information about system functionality, since notification precedes any decision (the ``timeline problem''), and that the ``envisaged consequences'' in Article 15 GDPR are likewise forward-looking, describing what a system will do rather than why a particular decision was reached. At most, they concluded, the GDPR establishes a ``right to be informed''. Their analysis rests on the articles and gives little weight to the recitals, which are not binding. \citet{kaminski2019right} criticises this as overly formal, since recitals and regulatory guidance ``strongly indicate how enforcers and eventually courts will likely interpret the text''. Taking them into account, a different picture emerges: Although the term ``explanation'' does not appear in the GDPR's articles, Recital~71 lists an explanation of the decision among the safeguards for individuals subject to automated decision-making. The WP29 guidelines stress that data subjects can only challenge a decision if they understand how it was made, although they read Article~15(1)(h) GDPR as concerning envisaged consequences rather than an explanation of a particular decision~\citep{wp29_2018_adm}. 
The CJEU has since settled the debate, confirming Kaminski's expectation: In \textit{Dun \& Bradstreet Austria}, it read Article~15(1)(h) in light of Recital~71 and Article~22(3) GDPR, thereby recognising a genuine right to an explanation \citep[para.~57]{DunBradstreet2025}. 
What remains open is the question of how exactly this right can be put into practice and what role XAI methods can play in this. 

Beyond the GDPR, other EU legislation provides similar rights. Article~86 of the AI Act gives persons affected by certain decisions based on the output of a high-risk AI system, such as those used in recruitment or credit scoring, a right to obtain an explanation from the deployer~\citep{aiact2024}. Despite some shared wording, this right differs in several aspects from the one provided in the GDPR~\citep{3716662.3716751, holtz2026transparency}. Furthermore, Article~18(8)(a) of the Consumer Credit Directive (Directive (EU) 2023/2225) requires Member States to give consumers a right to an explanation of creditworthiness assessments that involve automated processing of personal data.
However, since the CJEU decision in \textit{Dun \& Bradstreet Austria} concerns the GDPR, we focus on the GDPR in the remainder of this paper, although the Court's reasoning may inform the interpretation of these instruments.

\subsection{XAI and contestability}
\label{xaiandContestability}
Machine learning models are commonly perceived as black boxes whose reasoning from inputs to outputs is opaque \citep{burrell2016machine}. XAI seeks to address this opacity and serve pragmatic objectives such as trust, causality, fairness, transferability, and informativeness~\citep{lipton2018mythos}, as well as recourse and contestability \citep{wachter2017counterfactual}. Of these, contestability is the one that connects XAI most directly to the legal framework outlined above, since the CJEU in \textit{Dun \& Bradstreet Austria} interprets Article 15(1)(h) GDPR as requiring information that enables data subjects to understand and challenge automated decisions. We therefore review XAI with a focus on this objective.

In practice, XAI is organised not around these pragmatic objectives, but around established XAI techniques (e.g. LIME, counterfactual explanations, and SHAP \citep{molnar2020interpretable}) and taxonomies (e.g., local/global, model-agnostic/model-specific, and post-hoc/ante-hoc \citep{speith2022review}). Consequently, it often remains unclear whether, and under what conditions, a particular technique, or XAI as a methodology, can actually serve a given pragmatic goal \citep{freiesleben2023dear}. Yet enabling users to monitor and, where necessary, challenge algorithmic decisions was an explicit motivation behind several techniques that have become staples of XAI. \citet{ribeiro2016should}, for example, present LIME as a way to assist users in deciding whether to trust individual predictions, and  \citet{wachter2017counterfactual} go further, arguing that counterfactual explanations can enable individuals to understand, contest, and respond to unfavourable decisions, potentially satisfying the requirements of the GDPR without requiring access to the underlying model.

More recent work challenges the assumption that XAI techniques such as LIME and counterfactual explanations directly enable contestability. \citet{stewart2026beyond} questions the assumption that greater transparency necessarily translates into an ability to contest decisions. Reviewing 168 legal cases, the author shows that explanations provided by decision makers often fail to support contestability because they lack the evidence necessary to substantiate a challenge. \citet{huang2026counterfactual} examine failure modes underlying erroneous decisions and find that counterfactual explanations expose only some of them. They therefore propose a multi-shot approach in which decision subjects can query the model with their own counterfactuals a limited number of times. 

Finally, \citet{freiesleben2026explainable} show that counterfactual explanations, LIME, and anchors --- even when combined with correct assumptions about how decisions should behave, such as continuity or monotonicity --- may reveal only that \emph{some} decision in an individual's neighbourhood is erroneous, rather than establishing that the individual's own decision is erroneous. Contestability therefore requires forms of evidence and interaction that go beyond conventional XAI: access to the feature values actually used in the decision, information about predictive multiplicity \citep{Breiman_2001_StatisticalModeling, Marx_2020_PredictiveMultiplicity}, and an opportunity to submit overriding evidence the model failed to consider. Whether existing XAI methods can provide this information under the legal standard articulated by the CJEU remains an open question, and one this paper addresses.

\section{Legal implications of \textit{Dun \& Bradstreet Austria} on the right to explanation}
CJEU judgments can settle long-running legal debates. For the right to explanation, we now have such a landmark ruling: The CJEU's judgment in \textit{Dun \& Bradstreet Austria} clarifies which explanation qualifies as ``meaningful information'' under Article 15(1)(h) of the GDPR. Understanding what these requirements entail for the design and evaluation of XAI methods demands close examination of the Court's reasoning. This section first outlines the \textit{Dun \& Bradstreet Austria} case and then derives four legal requirements from the ruling.

\subsection{The \textit{Dun \& Bradstreet Austria} ruling}
The case arose when an applicant, referred to in the judgment as CK, was refused a mobile phone contract of EUR~10 per month by a mobile operator after an automated credit assessment by Dun \& Bradstreet Austria GmbH (D\&B) found her insufficiently creditworthy. When the applicant requested ``meaningful information about the logic involved'' under Article~15(1)(h) GDPR, D\&B disclosed little beyond the fact that certain socio-demographic data had been ``given equal weighting''~\citep[para.~20]{DunBradstreet2025}. The Administrative Court of Vienna referred the matter to the CJEU, asking what this information must contain to be sufficiently ``meaningful'', and how the right of access relates to trade secrets. 
In its judgment of February 2025 (C-203/22), the Court held that Article~15(1)(h) GDPR confers a genuine right to an explanation of the procedure and principles actually applied to the individual's personal data in reaching the decision~\citep[paras.~57--58]{DunBradstreet2025}. Trade secrets cannot justify refusing that explanation outright. Instead, the competent supervisory authority or court must balance the interests involved case by case~\citep[para.~76]{DunBradstreet2025}.

\subsection{Legal requirements for explanations}
\label{legalreqs}

From the Court's reasoning, we derive four requirements for explanations. We also point out tensions between them, which Section~\ref{sec:xai} illustrates further.\\

\textbf{R1: Explanations should be decision-specific.}
\label{sec:r1}
The explanation must concern the individual's actual decision, not how the model works in general. The Court states this in its central holding:

\medskip
\begin{center}
\fbox{\parbox{0.9\linewidth}{
\small
``[\ldots] Article~15(1)(h) of the GDPR affords the data subject a genuine right to an explanation as to the functioning of the mechanism involved in automated decision-making of which that person was the subject and of the result of that decision.''~\citep[para.~57]{DunBradstreet2025}
}}
\end{center}
\medskip

The Court grounds this requirement in Recital~71 GDPR, which lists the right ``to obtain an explanation of the decision reached''. It restates the point in its answer to the referring court: the explanation concerns the personal data ``concerning that person'' used to obtain ``a specific result, such as a credit profile''~\citep[paras.~58, 66]{DunBradstreet2025}. The information CK received from D\&B illustrates the point. D\&B told her that, to obtain her score, ``certain socio-demographic data concerning [her] had been `given equal weighting'\,''~\citep[para.~20]{DunBradstreet2025}. This describes the method in general terms rather than how her data led to her result, and is therefore not decision-specific. A general description of how the model works may form part of an explanation, but it is not enough on its own.

Conversely, full disclosure of the algorithm would technically cover both the general workings of the model and the specific decision. However, the Court, following the WP29's guidelines~\citep{wp29_2018_adm}, states that an explanation need not entail a ``complex explanation of the algorithms used or disclosure of the full algorithm''~\citep[para.~60]{DunBradstreet2025}. We argue that this points towards local explanations~\citep{molnar2020interpretable, speith2022review}, for two reasons. First, as models grow more complex, disclosing the full algorithm will not help the data subject understand the decision they were subject to, which conflicts with R3 (see below). Second, the data subject's right of access must be balanced against the rights of others, including the controller's trade secrets and intellectual property (Art.~15(4) GDPR, Rec.~63), which full disclosure would put at risk. \\

\textbf{R2: Explanations should reveal which personal data were used and the logic applied to it to reach the decision.}
\label{sec:r2}
Requirement 2 has two parts. The first is \emph{which} personal data were used: the explanation must identify the personal data of the data subject that were taken into account in reaching the decision. The second is \emph{how} they were used, meaning the procedure and principles applied to them \citep[para.~61]{DunBradstreet2025}. 

\medskip
\begin{center}
\fbox{\parbox{0.9\linewidth}{
\small
``[\ldots] the right to obtain `meaningful information about the logic involved' [\ldots] must be understood as a right to an explanation of the procedure and principles actually applied in order to use, by automated means, the personal data of the data subject with a view to obtaining a specific result [\ldots].''~\citep[para.~58]{DunBradstreet2025}
}}
\end{center}
\medskip
 
From a technical perspective, the first part is less demanding as the input variables to a model are generally known to the controller by design. Our analysis therefore focuses on the second part. The key word in the second part is \emph{actually}: the explanation must reflect what the system in fact did with this person's data, rather than how it was designed or intended to work in general. 

The facts of the case make this requirement central. The profile D\&B supplied to the mobile operator led to a refusal, yet the creditworthiness D\&B communicated to CK directly appeared ``very good''~\citep[para.~27]{DunBradstreet2025}. For the referring court, this raises the question of whether the information D\&B already transmitted to CK is accurate at all, and whether the information provided under Article~15(1)(h) GDPR, must enable its accuracy to be verified~\citep[para.~33]{DunBradstreet2025}. In this context, the CJEU clarifies three things. First, the possibility for the data subject to verify the accuracy of their personal data is covered not by Article~15(1)(h) GDPR,  but by the introductory sentences of Article~15(1). Second, Article~15 GDPR guarantees access to the actual profile~\citep[para.~64]{DunBradstreet2025}. So, should there be uncertainty as to whether the explanation is based on actual data, including the actual profile, Article~15 GDPR allows access to this information. Third, the CJEU makes clear that an explanation must be given with respect to the actual profile~\citep[para.~65]{DunBradstreet2025} --- which is only logical given the Court's requirement to set out the procedure and principles actually applied.

The faithfulness of an explanation thus becomes a legal question, not only a technical one~\citep{Fresz2026}. Where an explanation method approximates a model's behaviour rather than reading off its decision procedure, it is open to question whether it describes the logic that was actually applied. For models whose internal decision procedure is not itself interpretable, providing such an account may not be feasible at all~\citep{engelfriet2025uninterpretable}. In XAI terms, R2 therefore asks whether an explanation method identifies the features that entered the decision and faithfully reflects the role they actually played in producing this person's outcome.\\

\textbf{R3: Explanations should be intelligible to individuals subject to automated decisions.}
\label{sec:r3}
Article~12(1) GDPR requires any communication under Article~15 GDPR to be given ``in a concise, transparent, intelligible and easily accessible form, using clear and plain language''. 
The Court applies this directly to explanations of automated decisions. 

\medskip
\begin{center}
\fbox{\parbox{0.9\linewidth}{
\small
``Those requirements cannot be satisfied either by the mere communication of a complex mathematical formula, such as an algorithm, or by the detailed description of all the steps in automated decision-making, since none of those would constitute a sufficiently concise and intelligible explanation.''~\citep[para.~59]{DunBradstreet2025}
}}
\end{center}
\medskip

The Court derives intelligibility from two sources. The first is the transparency obligation in Article~12(1) GDPR ~\citep[paras.~48--50]{DunBradstreet2025}. The Court holds that this obligation applies to all information covered by Article~15 GDPR, including information on automated decision-making~\citep[para.~48]{DunBradstreet2025}. Its purpose is to ensure that the data subject is able ``fully to understand'' the information provided~\citep[para.~49]{DunBradstreet2025}. The explanation must therefore cover all relevant information on the procedure and principles applied, and at the same time be concise and intelligible~\citep[para.~50]{DunBradstreet2025}. The second is the word ``meaningful'' itself, which, in the German and English versions of the GDPR, refers both to good intelligibility and to the information having some value~\citep[para.~40]{DunBradstreet2025}. Following the WP29's guidelines on automated decision-making~\citep{wp29_2018_adm}, the Court adds that the controller should find simple ways to convey the rationale or criteria behind the decision~\citep[para.~60]{DunBradstreet2025}. It also notes the WP29's call for ``real, tangible examples''~\citep[para.~45]{DunBradstreet2025}.
 
An explanation can therefore be technically faithful and complete but still fail R3. 
Full decision paths through a large model would be rejected by the Court~\citep[para.~59]{DunBradstreet2025}, and raw model weights or feature-attribution vectors without context would likely fail for the same reason. The Court's underlying reasoning is functional: an explanation must enable the data subject to understand the reasons for the decision, so that they can express their view and contest it~\citep[paras.~55--56]{DunBradstreet2025}. The Court also rules out complexity as an excuse, since the difficulty of the operations involved does not relieve the controller of the duty to explain~\citep[para.~61]{DunBradstreet2025}.
Since the data subject will in most cases be a layperson without technical expertise, the explanation must be generally intelligible and cannot be overly complex. Where the data subject is a child, this requirement is even stricter (Art.~12(1) GDPR). 
While sensible, this compounds the difficulty noted above: stating the procedure and principles actually applied is challenging in itself, and R3 additionally demands them to be stated in a form a layperson can follow. \\

\textbf{R4: Explanations should enable individuals to contest decisions.}
\label{sec:r4}
Article~22(3) GDPR guarantees, at least, the right to obtain human intervention, to express one's point of view and to contest the decision~\citep{GDPR2016}. The Court links Article~15(1)(h) directly to these rights.

\medskip
\begin{center}
\fbox{\parbox{0.9\linewidth}{
\small
``[\ldots] [T]he main purpose of the data subject's right to obtain the information provided for in Article~15(1)(h) of the GDPR is to enable him or her effectively to exercise the rights conferred on him or her by Article~22(3) of that regulation, namely the right to express his or her point of view on that decision and to contest it.''~\citep[para.~55]{DunBradstreet2025}
}}
\end{center}
\medskip
The Court emphasises that the main purpose of the explanation is to enable the data subject to \emph{effectively} exercise the rights conferred by Article~22(3). The explanation should therefore support the exercise of these rights. We understand this as the ability to follow how a decision concerning oneself was reached and to verify whether one's personal data were processed lawfully. We focus here on contesting rather than on expressing a point of view, since contesting has the stronger legal effect of the two: an explanation that enables a person to contest a decision will also enable them to express a view on it.
The Court recalls that the right of access must enable the data subject to ensure that their data are processed lawfully~\citep[para.~53]{DunBradstreet2025}, and Recital~63 GDPR describes that right as allowing the data subject ``to be aware of, and verify, the lawfulness of the processing''. 
This requirement brings together all previous requirements and defines the shared purpose they serve. R1 ties the explanation to the individual result which is what the person contests. R2 requires the explanation to reveal the data used and how they were used which are the grounds on which a decision can be challenged. R3 follows from the Court's observation that individuals who cannot understand the reasons for a decision cannot fully exercise their rights to express a view and to contest it~\citep[para.~56]{DunBradstreet2025}. In the Court's view, R1 -- R3 are necessary conditions. Whether an explanation fully meets the legal requirements, however, depends on whether it enables the data subject to contest the automated decision~\citep[paras.~55--58]{DunBradstreet2025}.

\subsubsection{Counterfactuals alone will not suffice}
\label{sec:counterfactuals-insufficient}
Paragraph~62 of the judgment could be read as endorsing counterfactual explanations:

\medskip
\begin{center}
\fbox{\parbox{0.9\linewidth}{
\small
``As regards, specifically, profiling such as that at issue in the main proceedings, the referring court could, inter alia, find that it is sufficiently transparent and intelligible to inform the data subject of the extent to which a variation in the personal data taken into account would have led to a different result.''~\citep[para.~62]{DunBradstreet2025}
}}
\end{center}
\medskip

Such a reading may appear to support the earlier argument of \citet{wachter2017counterfactual} that counterfactual explanations can satisfy the GDPR's explanation requirements without requiring access to a model's internal logic. However, the wording is permissive (the referring court \emph{could} so find), the example is given \emph{inter alia}, and it is tied to the kind of profiling before the Court, i.e. a credit score. It also follows directly from the paragraph that sets out what any explanation must achieve: that the data subject can understand which of their personal data have been used and in what way~\citep[para.~61]{DunBradstreet2025}. Information about variations is offered as one way of meeting that standard, not as a substitute for it.

From an XAI perspective, counterfactual explanations will also not generally satisfy the requirements set out above. A counterfactual states what change to the input would have produced a different outcome. It does not describe the procedure and principles by which the outcome was reached, e.g. in terms of how the inputs were combined, but simply reports how the model behaves near one data point. Moreover, counterfactuals are not always unique, i.e. multiple counterfactuals can exist for the same decision~\citep{Guenther2026, Bordt2022}. 
The data subject thus sees one of many possible accounts of their outcome, possibly deliberately selected by the data controller~\citep{Bordt2022}. We argue that counterfactuals might usefully complement an explanation but they cannot be assumed to satisfy the Court's requirements on their own.

\paragraph{In summary:} 
The following box sets out the four requirements we derive from the judgment.

\begin{tcolorbox}[title={Legal requirements from the \emph{Dun \& Bradstreet} ruling}, colback=black!05, colframe=black!60]

\begin{enumerate}[label=(R\arabic*), leftmargin=1cm]
    \item Explanations should be specific to the decision taken about the individual ~\citep[paras.~57-58]{DunBradstreet2025};
    \item Explanations should reveal which personal data were used and what logic was applied to reach the decision ~\citep[paras.~58, 61]{DunBradstreet2025};
    \item Explanations should be intelligible to the individual subject to the decision ~\citep[para.~59]{DunBradstreet2025};
    \item Explanations should enable the individual to contest the decision ~\citep[paras.~55-56]{DunBradstreet2025}.
\end{enumerate}
\end{tcolorbox}

\section{Can XAI meet the Court's standards?}
\label{sec:xai}

Having derived four requirements on explanations from \textit{Dun \& Bradstreet Austria}, a natural step is to turn to XAI and ask: Can XAI methods meet the Court's standards? Given that R1 requires explanations to be decision-specific while R3 demands them to be intelligible and thereby rules out the full disclosure of the algorithm or a detailed description of all the steps involved in the automated decision, we only consider widely used and most promising local post-hoc methods. We show that under certain circumstances one can plausibly argue that an XAI method fulfils R1 -- R4. We continue to show that in general, however, there is no explanation that reliably meets the legal requirements. 

\subsection{In idealised settings, explanations may fulfil the requirements}
\label{sec:xai-simple}

If we restrict ourselves to models of low complexity, explanations might reveal information that helps a layperson to understand how their decision was reached. We illustrate this with exemplary usages of anchors~\citep{Ribeiro2018} and counterfactuals~\citep{wachter2017counterfactual}. The latter might be what the Court had in mind when it suggested that informing the data subject of ``the extent to which a variation in the personal data taken into account would have led to a different result''~\citep[para. 62]{DunBradstreet2025} could qualify as sufficiently transparent and intelligible information (see Sec.~\ref{sec:counterfactuals-insufficient}). 

\paragraph{Anchor for a simple decision tree} Anchors provide minimal sufficient explanations of the applicant's prediction~\citep{Ribeiro2018}.\footnote{Anchors provide sufficient, not necessary, explanations for a given prediction. The information an anchor provides therefore holds only as long as its conditions are met; it says nothing about what happens once the feature values no longer satisfy the criteria it describes. By contrast, the question of how changed feature values would affect the prediction is addressed by counterfactual explanations ~\citep{wachter2017counterfactual}.} Suppose company A screens applicants with a decision tree trained on past hiring data. Anna applies and is rejected. Her path through the tree involves several conditions, but the anchor reduces them to those that suffice for the outcome. She may receive an explanation with an anchor of the following form: 

\begin{quotation}
  Applicants with less than 2 years of formal work experience and without a university degree are rejected. 30\% of all applicants are covered by this rule, and the model rejects all of them without exception. Thus, since you have 1 year of formal work experience and no university degree, your application was rejected.
\end{quotation}

In this idealised setting, the anchor may be argued to fulfil the requirements:
The rule directly applies to the applicant (R1); 
for a simple decision tree, the anchor directly reflects the logic applied to make the algorithmic decision for applicants with similar characteristics (R2);
the anchor can be presented to the user in a form that requires no technical knowledge (R3);
and it offers grounds to contest whether the reasons used by the model are actually sufficient (R4).

Note that Anna by Art. 15(1) GDPR is entitled to know which of her personal data was processed~\citep[para.~63]{DunBradstreet2025}. From this information alone, however, she does not know which of these data actually mattered. Only the anchor makes explicit which features the decision rests on, so she can identify gaps and ask for her application to be reconsidered.
In this case, Anna may argue that the decision neglects the fact that she has worked as a freelancer for four years and completed a vocational apprenticeship in the relevant field. Both are directly relevant for the position, but neither played a role in the decision.

\paragraph{Counterfactual explanation for an additive model}
Counterfactual explanations~\citep{wachter2017counterfactual}, instead of showcasing how certain features led to a decision, provide information about how a change to the features would change the decision outcome. When the Court in \textit{Dun \& Bradstreet Austria} refers to ``the extent to which a variation in the personal data taken into account would have led to a different result''~\citep[para.~62]{DunBradstreet2025}, this can be understood as a reference to counterfactuals. Suppose company B screens applicants with an additive scoring model: each feature, such as formal work experience, education, or a skills test, contributes a fixed number of points to a total score, and applicants above a threshold are invited to interview. Again, Anna applies and is rejected. In this case, she may receive the following counterfactual:

\begin{quotation}
Had you had one more year of formal work experience, your application would have been accepted.
\end{quotation}

The explanation is decision-specific (R1) and intelligible (R3).
One may as well argue that counterfactuals satisfy R2: A valid counterfactual reveals the logic insofar that it puts a specific decision in context with a different decision for another relevant (hypothetical) data point. In the specific case of additive models, the model sums independent contributions. Therefore, the counterfactual reveals to Anna that one additional year of experience would have been sufficient to reach the threshold. The contribution of a year remains the same regardless of her other attributes.
The counterfactual also grounds contestation (R4): Anna can see that she was just one year of formal experience short of being accepted, and that the model values only formal years. She may therefore again argue that freelance work and her vocational training should be considered as well, since both are relevant to the position.

\paragraph{Limitations} Even in these idealised settings, two caveats apply: First, both examples assume tabular data whose features laypeople can understand, so that an explanation phrased in terms of these features is one an applicant can relate to. The situation might be entirely different if website interaction data, such as how long someone takes to click or the time they spend reading, were used as a basis for predictions and explanations ~\citep{edwards2017slave}. Second, the explanations were contestation-enabling because of a fortunate fit with Anna's situation: the model's disregard for informal work experience became actionable because Anna worked as a freelancer and had a vocational qualification. An applicant provided with the same explanation but without such a history might have found nothing to contest. Whether an explanation enables contestation, and thus meets R4, depends on both the explanation and the circumstances of the person who receives it.

\subsection{In general, XAI cannot reliably meet the legal requirements}
\label{sec:xai-complex}
\paragraph{The reliability of XAI is challenged by model complexity}
Suppose the decision model is not a shallow decision tree but a gradient-boosted ensemble of hundreds of decision trees. In this setting, an anchor will either become long and complex, thereby violating requirement R3 or lose faithfulness to the model (R2). In the latter case, the rule only approximates the model's behaviour, with a precision below one (for example, the 0.95 threshold commonly used for anchors), meaning that it does not hold for every applicant it covers. In other words, there is a conflict between R2 and R3.
This problem is not specific to anchors: \citet{Guenther2026} show that for sufficiently rich classes of decision functions, simple explanations cannot contain information about the prediction behaviour of the model beyond the explained point.

\paragraph{The reliability of XAI is challenged by the heterogeneity of contestability}
R4 requires that an explanation enable the data subject to contest the decision.
However, contestation is heterogeneous in that a decision can be challenged for different reasons. The model may rely on a feature that should not determine the outcome, treat similarly situated applicants inconsistently~\citep{waller2025beyond}, use incorrect personal data, or ignore relevant data. Some of these grounds only require knowing which personal data were used, which the right of access already guarantees (Art. 15(1) GDPR)~\citep[paras.~53, 63]{DunBradstreet2025}. Others require knowing which data actually drove the decision, which is precisely the information an explanation is meant to provide. 
Different methods expose different problems ~\citep{freiesleben2026explainable}, 
and no single explanation can be assumed to reveal all information relevant to contesting a decision.

This limitation is particularly important because the data subject may not know what to look for. An anchor, for instance, identifies conditions sufficient for a prediction, but does not reveal whether the model relies on inappropriate features for other applicants. Anna's counterfactual tells her that one more year of formal work experience would have changed the outcome, but it describes only one change close to her case and does not establish whether changes to other features would also have changed it~\citep{Bordt2022}. Although some potential problems can be anticipated and investigated through systematic checks \citep{Raji2020closing}, including statistical tests for discriminatory outcomes \citep{Wachter2021fairness}, contestation may also depend on problems that these checks do not cover. Consequently, an explanation that provides a basis for contestation in one respect cannot be relied upon to reveal every problem that might warrant challenging the decision.

\paragraph{The reliability of XAI is challenged by the adversarial nature of the setting}
If we do not know what we are looking for, many explanations are valid for a given decision, yet few of them reveal the feature reliance one would want to contest. For counterfactual explanations, for instance, many valid counterfactuals do not expose reliance on a feature such as gender, and an adversarial model developer or controller may select exactly those~\citep{Bordt2022}. This is especially problematic for complex models.

\paragraph{Some grounds for contestation lie outside the XAI paradigm}
Finally, XAI methods explain the mapping from inputs to outputs, and some ways in which a decision can be unjustified do not show up in that mapping at all. The clearest case is a model trained on labels that measure the wrong concept. \citet{obermeyer2019dissecting} describe a widely used healthcare algorithm meant to identify patients with high medical need that was trained to predict healthcare costs instead. Because less money was spent on Black patients with the same level of need, it systematically under-ranked them. An explanation would have shown that low past costs lowered the score, but not that costs were the wrong target. An explanation that meets R1 -- R3 can therefore look sufficient and still give the person no indication of the reason their decision is wrong. We return to this in Section~\ref{discussion}.

\paragraph{Many explanation techniques are generally unsuitable} Despite the many general challenges that XAI faces in this context, it is important to say once that some methods are simply not suitable at all. The feature attribution method SHAP~\citep{Lundberg2017} is a prominent example for this. Suppose the applicant Anna, whose application was rejected, is told that education contributed $+0.3$ to her score, skill test $+0.1$, and formal work experience $-0.5$. Each number is the average change in the prediction when the feature is made available to the model, averaged over all combinations of the other features and over a reference population chosen by the controller. The three numbers add up to the difference between Anna's prediction and the average prediction. As the numbers decompose a single output, this is decision-specific information (R1). However, it is not a description of the logic applied (R2), 
nor are the numbers intelligible (R3).
What ``$-0.5$ for formal work experience'' means can only be stated by reference to the averaging construction behind it~\citep{Sundararajan2020}. It is not a probability, not a threshold and not a quantity the applicant could have changed, and it invites the misreading that more formal work experience would have led to a different decision, which it does not imply~\citep{Kumar2020}. Empirical studies point the same way: even data scientists who use SHAP routinely over-trust it and often cannot say accurately what its output shows~\citep{Kaur2020}, and non-expert users have been found to understand a decision no better with a feature-importance explanation than without one~\citep{Bertrand2023}. Like the mathematical formula the Court rejects~\citep[para.~59]{DunBradstreet2025}, SHAP values are only interpretable  for someone who knows how they are calculated. As a result, they offer little to contest (R4). The applicant cannot tell whether a feature was used in an impermissible way, since a negative attribution for formal work experience does not establish it was decisive~\citep{Huang2024}, and they cannot tell what would have changed the outcome.

\section{Discussion and outlook}
\label{discussion}
What remains is the question of what our analysis implies in concrete terms for those who must provide explanations. 
We first step back and ask why the law grants a right to explanation in the first place, namely as a remedy for opaque processes and the resulting power imbalances. We then assess whether XAI is fit for this purpose and discuss what kind of contestation the Court requires. We close with take-aways for computer scientists.

\paragraph{Explanations should serve as a remedy for opaque processes and resulting power imbalances}
So far, we have treated the purpose of the right to explanation as enabling data subjects to understand and contest decisions about them~\citep[paras.~55--58]{DunBradstreet2025}. But why should data subjects be able to contest decisions at all? The CJEU in \textit{Dun \& Bradstreet Austria} closely links the right to explanation with the GDPR's principle of transparency (Arts.~5(1)(a) and 12(1) GDPR, Recs.~39 and 58)~\citep[paras.~48--50]{DunBradstreet2025}. On this basis it requires the information under Article~15(1)(h) to be ``provided in a concise, transparent, intelligible and easily accessible form''~\citep[para.~50]{DunBradstreet2025}. According to Recital 58 of the GDPR, ``[t]his is of particular relevance in situations where the proliferation of actors and the technological complexity of practice make it difficult for the data subject to know and understand whether, by whom and for what purpose personal data relating to him or her are being collected [\dots]''. 
The WP29's guidelines on transparency furthermore stress that ``[t]ransparency is intrinsically linked to fairness and the new principle of accountability under the GDPR''~\citep{wp29_2018transparency}. It should enable citizens to trust the processes they are affected by, ``by enabling them to understand, and if necessary, challenge those processes''~\citep{wp29_2018transparency}. 
Transparency, and by extension explanations, thus seem to serve as a remedy where individuals face opaque, complex processes and the resulting power imbalances: it is meant to let them retain control over how their personal data is processed and to hold controllers accountable. Contestation is the means to this end.

\paragraph{Given the legal requirements for an explanation, is XAI fit for purpose?}
The idea of explanations enabling control and accountability over opaque processes falls prey to what \citet{engelfriet2025uninterpretable} calls the ``principal reason fallacy'', that is, ``the belief that every algorithmic decision can be traced back to a single, stable, human interpretable rationale''. In Section \ref{sec:xai}, 
we showed that XAI is of very limited use when it comes to explaining an automated decision to data subjects in a way that concerns their specific result (R1), provides them with ``meaningful information'' about the logic that was actually applied in an intelligible way (R2 \& R3), and furthermore enables them to contest the decision they faced (R4).
Only a few methods, such as anchors and counterfactuals, can in principle meet all four requirements at once. But even these methods satisfy all requirements only in very confined settings, where the underlying algorithm is already simple.
For complex algorithms, an explanation either becomes hard to understand or increasingly meaningless because of imperfect precision or low coverage of the explanation~\citep{Guenther2026}. Yet current AI development favours ever more data and more complex models --- such as large language models, which we do not cover in this paper, as the difficulties we identify for complex models would only be amplified there. XAI alone therefore cannot be the safeguard that lets individuals retain control over the algorithmic processing of their personal data.

\paragraph{What kind of contestation does the CJEU require?}

How much XAI can contribute depends on what kind of contestation the Court requires: contestation on any grounds, that is, on any way personal data might be processed unlawfully, or something narrower. While the WP29's guidelines on transparency~\citep{wp29_2018transparency} suggest the former, the latter might be more realistic given the limited insight one can have into complex algorithms~\citep{Guenther2026} and the many options data controllers have to hide information they do not want to disclose through non-unique explanations~\citep{Bordt2022}.
The Court itself is hesitant to make concrete suggestions on what kind of information would qualify as meaningful. It only indicates that it may suffice to inform the data subject of ``the extent to which a variation in the personal data taken into account would have led to a different result''~\citep[para.~62]{DunBradstreet2025}, which can be understood as referring to counterfactuals. 
Counterfactuals, however, link more naturally to recourse than to contestation \citep{freiesleben2026explainable}. While both aim to change a decision, they rest on different assumptions. Contestation allows for the possibility that the decision is erroneous and should be overturned. Recourse assumes the underlying process to be sound and asks only which changes to the input would yield a more favourable outcome~\citep{freiesleben2026explainable}. A counterfactual therefore supports contestation only where it points to changes that should make no difference, such as a change in gender. The Court's suggestion may thus serve recourse rather than contestation.

One promising way of going beyond recourse is to formulate specific ``dimensions of contestation'', that is, unwanted correlations to look for. A targeted search for counterfactuals or anchors that reveal such unwanted correlations might be useful for uncovering grounds for contestation rather than merely enabling recourse. Who would define these dimensions, and whether they can be fixed in advance at all, remain open, since a predefined list cannot anticipate the grounds on which an individual may wish to contest a decision. 
An option to address this would be to let data subjects probe the model themselves with a limited number of inputs of their choice~\citep{freiesleben2026explainable, huang2026counterfactual,stewart2026beyond}. Such probing extends the Court's suggestion of informing data subjects how a variation in their data would have affected the result~\citep[para.~62]{DunBradstreet2025}, but leaves the choice of variation, and thus of the dimensions to examine, to them rather than to the controller.

Contestation may further draw on evidence that the model did not consider at all. The right of access (Art.~15(1) GDPR)~\citep[para.~63]{DunBradstreet2025} grants data subjects information about what personal data were used and allows them to verify their correctness. Beyond that, they should also be allowed to submit additional evidence~\citep{freiesleben2026explainable}; Anna's freelance work in Section~\ref{sec:xai-simple} is a case in point.

\paragraph{Take-aways for computer scientists}
Given the complex relationship between the legal requirements on explanations and the current state of XAI, we summarise the main take-aways for computer scientists working on automated decision-making.

\begin{tcolorbox}[title={Take-aways for providing explanations after the CJEU's \textit{Dun \& Bradstreet Austria} ruling}, colback=black!05, colframe=black!60]
The CJEU requires that explanations (R1)~be decision-specific, (R2)~reveal which personal data were used and what logic was applied to make the decision, (R3)~be intelligible to individuals subject to decisions, and (R4)~enable individuals to contest decisions. Our analysis yields two take-aways:
\begin{enumerate}[leftmargin=0.5cm]
    \item Use simple algorithms for automated decision-making. For these simple algorithms, current XAI methods could fulfil the legal duties (see Section~\ref{sec:xai-simple}).
    \item If it is necessary to use complex algorithms for decision-making, we do not see how current XAI methods could reliably fulfil the Court's requirements (see Section~\ref{sec:xai-complex}). More legal guidance is needed on how to resolve the tensions between these requirements, for instance by clarifying what contestation entails, to aid the XAI community in developing more targeted methods.
\end{enumerate}
\end{tcolorbox}

\section{Conclusion}
In this work, we closely examined the \textit{Dun \& Bradstreet Austria} ruling, where the CJEU --- after roughly a decade of scholarly debate --- confirms the GDPR's right to explanation in certain cases of automated decision-making.
We then distilled four legal requirements the Court formulates for explanations of algorithmic decisions: An explanation needs to address the data subject's specific result (R1), it needs to provide the data subject with ``meaningful information'' about the logic actually applied in a way that the data subject understands (R2 \& R3), with the goal to enable the data subject to exercise their rights under the GDPR, in particular to formulate their point of view as well as contest the decision made on them (R4). 
The goal of this work is to make the ruling accessible to an ML audience and to raise awareness for its relevance for the field of XAI. However, the mapping of the most promising XAI methods with respect to the Court's requirements revealed how current XAI methods fall short of meeting the legal standards. Part of the gap lies in what the judgment appears to presuppose: that the ``inner workings'' of a complex algorithm can be condensed into a rationale a person can follow --- an assumption \citet{engelfriet2025uninterpretable} criticises as the ``principal reason fallacy''. The other part lies in XAI itself: for complex models, explanations that are both faithful and intelligible may not exist (Section~\ref{sec:xai-complex}).
We nevertheless see how XAI can make a valuable contribution in scrutinising algorithmic decisions. This requires careful embedding into additional measures such as providing general information about a data controller's design choices, for example the rationale behind the data curation process,
complemented by procedural means of providing additional information or probing the algorithm~\citep{stewart2026beyond, freiesleben2026explainable}.
Furthermore, we believe that XAI would be especially beneficial if used for answering specific questions instead of attempting to extract a ``general logic'' of the algorithm. This approach would acknowledge how post-hoc understanding of complex algorithms is limited --- an insight that, from a learning-theoretic perspective, is far from new~\citep{Guenther2026}. Still, this approach would allow for explicitly searching explanations that reveal certain aspects of an algorithms with respect to the data subject and leave less room for data controllers to select only uncritical explanations~\citep{Bordt2022}.

\section*{Ethical considerations statement}
This work does not involve human participants and does not involve new data collection. A potential risk concerns how companies deploying automated decision systems might interpret our findings. First, our result that current XAI methods fall short of the requirements in \textit{Dun \& Bradstreet Austria C-203/22}  could be taken as evidence that meaningful explanations are impossible and therefore not owed. This interpretation is mistaken because our results describe the limitations of current technical approaches, not the scope of the legal obligation. Second, our observation that simpler models fare better could be used to suggest that adopting an interpretable model is sufficient to meet the GDPR's requirements. It is not, since an interpretable model can still rely on inaccurate personal data or discriminatory proxies.

\section*{Generative AI usage statement}
The authors used generative AI tools (Claude Sonnet 5.5 and Opus 5.5) to assist with grammar checking, wording refinement, literature searches, and reviewing the manuscript for clarity and structure. All suggestions were critically evaluated by the authors, who retain full responsibility for the scientific content, arguments, analysis, and conclusions presented in the paper.

\begin{acks}
We thank Madeleine Waller, Karolin Frohnapfel, Tabea Frisch, Mila Gorecki, Michelle Acevedo Callejas, Fynn Neurath, and Eric G{\"u}nther for their valuable feedback. This work has been supported by the German Research Foundation through the Cluster of Excellence ``Machine Learning -- New Perspectives for Science'' (EXC 2064/1 number 390727645) and  DFG Project 560788681, the Carl Zeiss Foundation through the CZS Center for AI and Law, and the International Max Planck Research School for Intelligent Systems (IMPRS-IS).
\end{acks}

\bibliographystyle{ACM-Reference-Format}
\bibliography{references}

\appendix
\section{Appendix --- worked examples on a public dataset}
\label{app:worked}

The argument in Sections \ref{sec:xai} and \ref{discussion} uses hypothetical examples. This appendix shows the same effects with real models on a public dataset. 

\subsection{Dataset}
We use the ACSIncome task from the \texttt{folktables} package~\cite{ding2021retiring}: person records from the 2018 American Community Survey (1-Year, California). Following folktables, we keep people older than 16 who report an income of more than \$100 and usually work at least one hour per week. This gives 195{,}665 people, of whom 41.1\% earn more than \$50{,}000, meaning that always predicting the majority class gives a baseline accuracy of 58.9\%. The models predict exactly this: whether a person's income is above \$50{,}000. We use this task as an illustration, treating the prediction as a stand-in for the automated decisions discussed in Sections \ref{sec:xai} and \ref{discussion}.

Each person is described by ten features: age, hours worked per week, education (24 ordered levels), class of worker, marital status, occupation, place of birth, relationship to the householder, sex, and race. So that explanations can be read as sentences, occupation (about 530 codes) is grouped into the 25 major occupation groups of the 2018 PUMS data dictionary, and place of birth (about 220 codes) into the Census Bureau's 8 world areas of birth. All models and all explanation methods see the same ten grouped features.

The people are split at random into training (60\%, 117{,}399 people), validation (20\%, 39{,}133) and test (20\%, 39{,}133) sets, stratified by the outcome and with a fixed seed. All explanations are computed for test people.

\subsection{Models}
We train three models of increasing complexity, matching the cases discussed in the paper. The first is a decision tree of depth~4 (scikit-learn, with at least 50 people per leaf), the ``simple decision tree'' of Section~\ref{sec:xai-simple}. The second is XGBoost with 300 trees of depth up to~6, the ``gradient-boosted ensemble of hundreds of decision trees'' of Section~\ref{sec:xai-complex}. The third is a neural network (PyTorch) with two hidden layers of 64 and 32 units, trained with early stopping on the validation set. Each model does its own encoding internally, so every explanation method works on the same ten human-readable features. A model predicts ``over \$50{,}000'' when its predicted probability is at least 0.5.
Table~\ref{tab:e0-performance} reports their performance. The decision tree reaches a test accuracy of 0.770, XGBoost 0.821 and the network 0.819.

\begin{table}[h]
\centering
\small
\setlength{\tabcolsep}{4pt}
\caption{Accuracy on the training, validation and test sets, and test AUC, on ACSIncome (CA, 2018; outcome: income above \$50,000). 117,399 training, 39,133 validation and 39,133 test people. Always predicting the majority outcome gives a baseline accuracy of 0.589.}
\label{tab:e0-performance}
\begin{tabular}{>{\raggedright\arraybackslash}p{2.3cm}rrrr}
\toprule
Model & Train & Val. & Test & Test AUC \\
\midrule
Decision tree & 0.768 & 0.771 & 0.770 & 0.837 \\
XGBoost & 0.837 & 0.821 & 0.821 & 0.903 \\
Neural network & 0.824 & 0.820 & 0.819 & 0.901 \\
\bottomrule
\end{tabular}
\end{table}

\subsection{Explanation methods}
Anchors~\cite{Ribeiro2018} are computed with Alibi's \texttt{AnchorTabular}~\cite{klaise2021alibi} at its default precision target of 0.95, and their coverage and precision are also measured on the test set. Alibi returns one anchor per run. Among the rules it tests that meet the precision target, it returns the one that applies to the most people. We run it once per person and model and report the anchor it returns. Counterfactual explanations are computed with DiCE~\cite{mothilal2020dice}. We use its default settings, so any feature may change, and ask for four counterfactuals per person.\footnote{Strictly speaking, these are not counterfactuals in the causal sense. A causal counterfactual asks what would have happened had something been different, and answering it requires a full causal model of how the features depend on each other~\cite{pearl2009causality}. Like the counterfactual explanations common in XAI, ours use no such model. They change some of the model's inputs while holding all others fixed and record what the model then predicts, so they are flip tests of the model.} An exhaustive search additionally finds every single-feature change that flips the prediction. From it we take the nearest single-feature counterfactual, the single change that is smallest relative to the feature's range, where any change of category counts as a full step.

\subsection{Simple models: an anchor can be faithful}
Figure~\ref{fig:app-e1} shows one person, the questions the depth-4 tree actually asks them, and the anchor Alibi returns. The anchor has a single condition, and the tree predicts \$50{,}000 or less for everyone who meets it, so on a simple model the anchor can be a faithful summary of the model's logic. For 64\% of 200 test people whom the tree predicts to earn \$50{,}000 or less, taken in random order, Alibi returns an anchor that is exact for the tree, meaning the tree predicts \$50{,}000 or less for everyone who meets it.

\begin{figure*}[h]
\centering
\footnotesize
\begin{minipage}[t]{0.32\textwidth}
\vspace{0pt}
\centering
\begin{tabular}{c}
\toprule
Age $= 36$ \\
Class of worker $=$ private company \\
Education $=$ high school diploma \\
Marital status $=$ married \\
Occupation $=$ construction \\
Region of birth $=$ Latin America \\
Relationship $=$ roomer or boarder \\
Hours per week $= 40$ \\
Sex $=$ male \\
Race $=$ some other race \\
\midrule
Prediction: \$50{,}000 or less \\
\bottomrule
\end{tabular}

\smallskip
(a) The person and the prediction
\end{minipage}
\hfill
\begin{minipage}[t]{0.34\textwidth}
\vspace{0pt}
\centering
\begin{tabular}{l}
\toprule
1. Education $\leq$ associate's degree? \ yes \\
2. Hours per week $\geq 40$? \ yes \\
3. Age $\geq 35$? \ yes \\
4. Education $\leq$ GED? \ yes \\
\midrule
$\Rightarrow$ predict \$50{,}000 or less \\
\bottomrule
\end{tabular}

\smallskip
(b) What the tree actually asks
\end{minipage}
\hfill
\begin{minipage}[t]{0.3\textwidth}
\vspace{0pt}
\centering
\fbox{\begin{minipage}{0.92\linewidth}
\textbf{IF} Education $\leq$ regular high school diploma\\
\textbf{THEN PREDICT} \$50{,}000 or less
\end{minipage}}

\medskip
Followed for all 11{,}045 test people\\
who meet the rule, without exception.

\smallskip
(c) The anchor explanation
\end{minipage}
\caption{An anchor on the depth-4 decision tree. (a) One test person and the tree's prediction. (b) The four questions the tree asks this person. (c) The anchor Alibi returns. The anchor has one condition, met by 11,045 test people; the tree predicts \$50{,}000 or less for every one of them. The person shown is the first test person, in a fixed random order, whose anchor has at most three conditions and is exact for the tree.}
\Description{Three panels. Left, a list of the person's ten features and the prediction. Middle, the four questions on the person's path through the tree. Right, a boxed rule: if education is at most a regular high school diploma, then predict 50,000 dollars or less.}
\label{fig:app-e1}
\end{figure*}

\subsection{Two methods, one individual}
The same model's prediction can be explained in different ways.
Figure~\ref{fig:app-e4-example} shows one person and the two explanations she receives. The anchor names her hours and her race. DiCE's counterfactual instead changes her age, education, marital status, occupation and hours. Only hours appears in both. This is due to the two explanation methods serving different goals. Anchors provide sufficient, not necessary, conditions for a given prediction. The information an anchor provides therefore only holds as long as its conditions are met; it says nothing about what happens once the feature values are changed such that they no longer meet the described criteria.
Counterfactuals, by contrast, reveal what changes would alter the outcome, here involving four features the anchor never mentions.

\begin{figure}[t]
  \centering
  \includegraphics[width=0.5\textwidth]{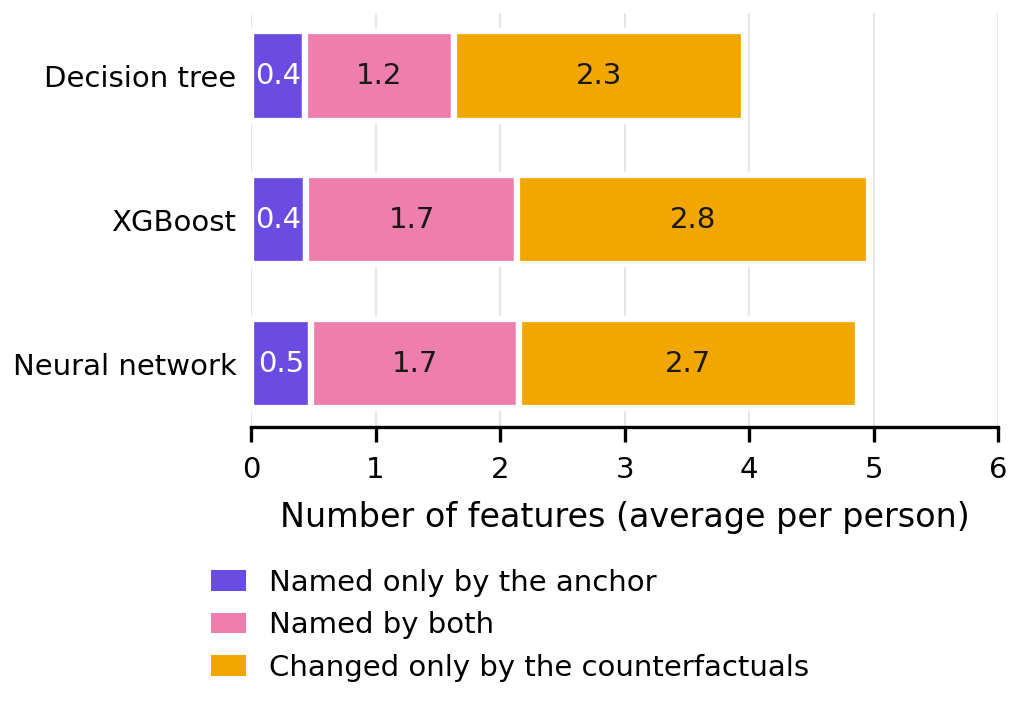}
  \caption{Features named only by the anchor, by both, and only by DiCE's
  counterfactuals, averaged over 100 test people whom all models predict to earn
  \$50{,}000 or less.}
  \Description{Stacked bars for the three models. The largest part of each bar
  is the features changed only by the counterfactuals.}
  \label{fig:app-e4}
\end{figure}

While the discrepancy between the features both explanation methods highlight might appear surprising, this is not a failure of the methods. It shows that they reveal different aspects of the ``logic'' behind a prediction. The pattern holds across the first 100 test people, in random order, whom all three models predict to earn \$50{,}000 or less, and for all three models (Figure~\ref{fig:app-e4}). On average the anchor names about two features, and the counterfactuals change two to three further features that the anchor never mentions.

\begin{figure*}[t]
\centering
\footnotesize
\begin{minipage}[t]{0.29\textwidth}
\vspace{0pt}
\centering
\begin{tabular}{c}
\toprule
Age $= 20$ \\
Class of worker $=$ private \\
Education $=$ grade 11 \\
Marital status $=$ never married \\
Occupation $=$ food preparation \\
Region of birth $=$ a US state \\
Relationship $=$ brother or sister \\
Hours per week $= 8$ \\
Sex $=$ female \\
Race $=$ some other race \\
\midrule
Prediction: \$50{,}000 or less \\
\bottomrule
\end{tabular}

\smallskip
(a) The person and the prediction
\end{minipage}
\hfill
\begin{minipage}[t]{0.28\textwidth}
\vspace{0pt}
\centering
\fbox{\begin{minipage}{0.92\linewidth}
\textbf{IF} Hours per week $\leq 32$\\
\textbf{AND} Race $=$ some other race\\
\textbf{THEN PREDICT} \$50{,}000 or less
\end{minipage}}

\medskip
Names \textbf{hours} and \textbf{race}. \\The anchor is met by 1,144 test people, and the model follows it for all but 8 of them.

\medskip
(b) The anchor explanation
\end{minipage}
\hfill
\begin{minipage}[t]{0.38\textwidth}
\vspace{0pt}
\centering
\fbox{\begin{minipage}{0.94\linewidth}
\raggedright
``Had you been 58, had a bachelor's degree, been divorced, worked in management, and worked 72 hours a week, the prediction would have been over \$50,000.''
\end{minipage}}

\medskip
Change \textbf{age}, \textbf{education}, \textbf{marital status},\\
\textbf{occupation} and \textbf{hours}.

\medskip
(c) The counterfactual explanation (DiCE)
\end{minipage}
\caption{The two explanations one person receives from the same XGBoost model.
(a) The person and the prediction. (b) The anchor names hours and race. (c) The first counterfactual DiCE returns changes age, education, marital status, occupation and hours. Only hours appears in both. Person: the first of 100 test people for whom XGBoost gives an anchor and DiCE returns a counterfactual.}
\Description{Three panels. Left, the person's ten features and the prediction. Middle, a boxed anchor rule on hours and race. Right, a box with DiCE's first counterfactual that changes age, education, marital status, occupation and hours.}
\label{fig:app-e4-example}
\end{figure*}

\subsection{One prediction, many valid explanations}
To illustrate our point in this section, we deliberately searched through the test people in random order and took the first woman whom XGBoost predicts to earn \$50{,}000 or less and who is predicted to earn over \$50{,}000 when only her sex is changed to male. Figure~\ref{fig:app-e5} shows her and the four counterfactuals DiCE returns for her XGBoost prediction. All four are valid, and each gives a different explanation. Whoever explains the prediction decides which one she sees, and has every reason to show one of the first three rather than Explanation~4, the only one that mentions her sex. Yet her sex does matter to the model. A flip test shows that, with every other input unchanged, the model's probability that she earns over \$50{,}000 rises from 0.44 to 0.72 when only her sex is changed to male, which turns the prediction to over \$50{,}000. A controller who shows Explanation~1, 2 or~3 therefore gives her a valid explanation that hides this.

\begin{figure*}[t]
\centering
\small
\newcommand{\xaibox}[2]{\fbox{\begin{minipage}[t][1.9cm]{0.455\linewidth}\raggedright
  \textbf{#1}\\[3pt]\itshape #2\end{minipage}}}
\begin{minipage}[t]{0.27\textwidth}
\vspace{0pt}
\fbox{\begin{minipage}[t][4.6cm]{0.92\linewidth}\raggedright
\textbf{Predicted \$50{,}000 or less}\\[6pt]
{\large\textbf{Woman, 63}}\\[4pt]
Doctorate degree\\
Works 8 hours a week\\
Local government, education\\
Married, born in the US\\
\vfill
\footnotesize Model: XGBoost. Her probability of earning over \$50{,}000 is
0.44; the cut-off is 0.50.
\end{minipage}}
\end{minipage}\hfill
\begin{minipage}[t]{0.7\textwidth}
\vspace{0pt}
\xaibox{Explanation 1}{``Had your marital status been `divorced', the
prediction would have been over \$50{,}000.''}\hfill
\xaibox{Explanation 2}{``Had you worked 62 hours per week instead of 8, the
prediction would have been over \$50{,}000.''}\\[6pt]
\xaibox{Explanation 3}{``Had you worked 20 hours per week instead of 8, the
prediction would have been over \$50{,}000.''}\hfill
\xaibox{Explanation 4}{``Had you been self-employed instead of a local
government employee, and male instead of female, the prediction would have been
over \$50{,}000.''}
\end{minipage}
\caption{One prediction, four valid explanations. All four are the
counterfactuals DiCE returns for this woman and the same XGBoost model, listed
with the one that mentions sex last. Person: the first test person, in a fixed
random order, who is female, is predicted to earn \$50{,}000 or less, and is
predicted to earn more when only her sex is changed.}
\Description{Left, a box describing the woman and her prediction. Right, four
boxes with counterfactual explanations. Three point to marital status or hours.
The fourth points to class of worker and sex.}
\label{fig:app-e5}
\end{figure*}

\end{document}